\documentclass[5p,times]{elsarticle}
\usepackage[T1]{fontenc}
\usepackage{graphicx}
\usepackage{booktabs}
\usepackage{amsmath,amssymb}
\usepackage{siunitx}
\usepackage{textcomp}
\usepackage{upgreek}
\usepackage{xcolor}
\usepackage{array}
\usepackage{makecell}
\usepackage{placeins}
\usepackage{stfloats}
\usepackage{tikz}
\usetikzlibrary{positioning,arrows.meta}
\usepackage{hyperref}
\hypersetup{colorlinks=true,linkcolor=blue!60!black,citecolor=blue!60!black,urlcolor=blue!60!black}

\newcommand{\modelname}{FundusThick}
\newcommand{\hybrid}{FundusThick+}
\newcommand{\ftbase}{FundusThick-Base}
\newcommand{\ftoct}{FundusThick-OCT}
\newcommand{\ftmulti}{FundusThick-Multi}
\newcommand{\um}{\,\ensuremath{\upmu}m}

\journal{Computers in Biology and Medicine}
\newcommand{\fitw}{\ifdim\width>\linewidth\linewidth\else\width\fi}
\begin{document}
\begin{frontmatter}
\title{Macular Thickness and Centre-Involving Diabetic Macular Edema from Infrared Fundus Images: A Controlled Benchmark of OCT-Supervised Methods on Public Data}
\author[a]{Sohaib Sulman\corref{cor1}}
\ead{i248068@isb.nu.edu.pk}
\author[b]{Akhtar Jamil}
\ead{akhtar.jamil@nu.edu.pk}
\author[a]{Muhammad Atif Saeed}
\ead{atif.saeed@isb.nu.edu.pk}
\author[c]{Alaa Ali Hameed}
\ead{alaa.hameed@istinye.edu.tr}
\author[d,e]{Roland Aydin}
\ead{roland.aydin@uni-saarland.de}
\cortext[cor1]{Corresponding author.}
\affiliation[a]{organization={Department of Data Science and Artificial Intelligence, National University of Computer and Emerging Sciences},city={Islamabad},country={Pakistan}}
\affiliation[b]{organization={Department of Computer Science, National University of Computer and Emerging Sciences},city={Islamabad},country={Pakistan}}
\affiliation[c]{organization={Department of Computer Engineering, Istinye University},city={Istanbul},country={Turkey}}
\affiliation[d]{organization={Department of Materials Science, Saarland University},city={Saarbr\"ucken},country={Germany}}
\affiliation[e]{organization={German Research Center for Artificial Intelligence (DFKI)},city={Saarbr\"ucken},country={Germany}}
\begin{abstract}
\textit{Background:} Diabetic macular edema (DME) is defined by retinal thickening on optical coherence tomography (OCT). Spectralis devices record a near-infrared (IR) fundus image with every OCT scan, which allows measuring how much thickness information the IR image carries.
\textit{Methods:} A controlled benchmark was built on public OLIVES data (87 patients, 3,038 eye-visits, 759 with clinical central subfield thickness, CST). Thickness maps extracted automatically from the paired OCT volumes, refined to second-grader boundary accuracy, served as training targets, and three published methods were trained under the same protocol on the same patient-level folds. Because the two source trials differ strongly in prevalence, the comparison is based on within-trial results. All models were also scored once on an unseen external cohort (FairVision, 2,775 paired scanning-laser and OCT images).
\textit{Results:} An average of fifteen U-Net networks reached a trial-stratified AUROC of 0.891 for centre-involving DME (pooled 0.938), a CST correlation of 0.767 and an error of 29.4\um. A constant median prediction gave 33.7\um\ and was better than every model within the low-prevalence trial; the limits of agreement were $\pm88\um$. A fifteen-seed average of the strongest baseline was equally accurate, and training without biomarker labels did not reduce accuracy. On the external cohort, the predicted and OCT-derived central thickness correlated only weakly ($r=0.121$; AUROC 0.660 for the thickest decile). Uncertainty-based referral showed no benefit over predicted thickness.
\textit{Conclusions:} IR images carry useful but limited thickness information that did not transfer to another site and protocol; among the tested U-Net variants, model averaging determined accuracy. The corrected index, folds, code and dated protocol are released at \url{https://github.com/Sohaibsul/fundusthick}.
\end{abstract}
\end{frontmatter}
\sloppy

\section{Introduction}
Diabetic retinopathy (DR) affects about one third of people with diabetes, and diabetic macular edema (DME) is its main cause of vision loss~\cite{wong2016nrdp,teo2021}. DME is defined anatomically as a thickening of the central retina, which is measured by optical coherence tomography (OCT) and summarised as a central subfield thickness (CST) above a device-specific cut-off~\cite{virgili2015,varadarajan2020}. Because OCT is rarely available in community screening, DR and edema are graded from two-dimensional fundus images~\cite{gulshan2016,ting2017}, and both human graders and algorithms trained on such grades miss many OCT-confirmed cases~\cite{varadarajan2020,lam2024meta,schmidterfurth2018}.

Every Spectralis OCT scan also records a near-infrared (IR) scanning-laser image of the same eye, so clinical archives contain large numbers of registered IR and OCT pairs. A network trained on such pairs can learn to predict the OCT thickness from the IR image alone. The accuracy of this prediction measures how much thickness information the IR image carries, which is the main question of this study. In current practice, however, these IR images are acquired together with an OCT scan, so the OCT result is already available for the imaged eye; a clinical role would require IR images acquired without OCT, which is not tested here and is discussed in Section~\ref{sec:disc}.

Earlier work predicted ci-DME labels or central thickness from colour photographs~\cite{arcadu2019,varadarajan2020,liu2022multicenter}, thickness maps from IR images~\cite{holmberg2020,ebrahimi2026}, from IR and colour images~\cite{sun2023m2frt} or from colour images~\cite{cheng2025gldrt}, and the CST from OLIVES fundus images after multimodal pre-training~\cite{sukei2024multimodal}. Most of these methods were developed on private cohorts and were never compared on the same patients, so their relative accuracy is unknown.

This paper is therefore presented as a benchmark and evaluation study. It does not propose a more accurate architecture, and its results show that none of the tested additions to an existing U-Net improves on a seed average of that U-Net. The evaluated configuration, called \modelname\ for brevity, is the U-Net of Ebrahimi~\cite{ebrahimi2026} with a heteroscedastic uncertainty head and B-scan biomarker heads, optionally with frozen foundation-model tokens. The contributions are:
\begin{enumerate}
\item A public, controlled benchmark: a corrected OLIVES index with a documented data flow and a duplicate audit, OCT-derived thickness targets whose boundary error is reported for every version, patient-level folds, and three published methods trained under the same protocol. The results are reported within each source trial, per eye, against constant and mean-map baselines and on an unseen external cohort.
\item Controlled analyses of the design factors: the loss and the biomarker head tested separately, training without any biomarker labels, foundation-model tokens, model averaging, input resolution, training-set size and robustness to image perturbations.
\item A line-pooled loss that turns B-scan labels into per-B-scan read-outs of nine OCT biomarkers.
\item A comparison of uncertainty scores under one common conformal calibration, and a test of OCT referral by uncertainty against simple baselines at a matched OCT burden.
\end{enumerate}

The remainder of the paper is organised as follows. Section~\ref{sec:rw} reviews related work. Section~\ref{sec:mm} describes the data, the targets, the evaluated networks, the uncertainty, the baselines and the evaluation protocol. Section~\ref{sec:res} reports the results, Section~\ref{sec:disc} discusses them together with the limitations, and Section~\ref{sec:conc} concludes with future work. The transfer of the networks to colour photographs (Supplementary Section S1), the reporting checklist (Supplementary Table S1), the confidence intervals of the main comparison (Supplementary Table S2) and the main tables on the original v1 targets (Supplementary Section S4, Tables S3--S5) are given in the Supplementary Material.

\section{Related Work}\label{sec:rw}
Deep networks detect referable DR from colour photographs at specialist level~\cite{gulshan2016,ting2017}. For edema, Varadarajan~\cite{varadarajan2020} trained an Inception-v3 classifier on photographs labelled from OCT and reached a ci-DME AUROC of 0.89, and a multicentre study confirmed its transfer~\cite{liu2022multicenter}. A meta-analysis nevertheless found a gap to OCT and a drop under external validation~\cite{lam2024meta}, and a recent autonomous screening system for DME from fundus photographs was validated by two external teams~\cite{bressler2025autonomous}. A single label also hides where the retina is thickened and by how much.

Several methods predict thickness directly. Arcadu~\cite{arcadu2019} predicted the central subfield and foveal thickness from about 18,000 colour photographs of two DME trials and reached an AUC of 0.97 for a CST above 250\um, without producing a map. DeepRT~\cite{holmberg2020} regressed thickness maps from IR images in a self-supervised setting, Sun~\cite{sun2023m2frt} combined IR and colour photographs, and Cheng~\cite{cheng2025gldrt} used a conditional diffusion model on colour photographs. Takahashi~\cite{takahashi2026multidevice} estimated total retinal thickness maps from colour photographs with RETFound features on multi-device data, and Ohn~\cite{ohn2026rnfl} compared four U-Net variants for nerve fibre layer thickness maps from fundus photographs. Ebrahimi~\cite{ebrahimi2026} used an EfficientNet-B0 U-Net with CBAM attention~\cite{woo2018cbam} on IR images and reported a map error of 30.4\um\ and a ci-DME AUROC of 0.869 on 531 private eyes. S\"ukei~\cite{sukei2024multimodal} pre-trained fundus and OCT encoders contrastively and fine-tuned them on OLIVES, reaching a CST $R^2$ of 0.286 from the fundus image on a hold-out set. None of these methods predicts OCT biomarkers or reports its own reliability.

Foundation models such as RETFound~\cite{zhou2023retfound}, RETFound-Green~\cite{engelmann2025green} and OCTCube~\cite{liu2024octcube}, and general encoders such as DINOv2~\cite{oquab2024dinov2,zhou2025generalist}, are usually fine-tuned for classification; whether their frozen tokens help a dense regression U-Net~\cite{ronneberger2015unet} is tested here. Heteroscedastic likelihoods~\cite{kendall2017} estimate aleatoric uncertainty, and averages of independently trained networks estimate epistemic uncertainty~\cite{lakshminarayanan2017}. Conformal prediction turns such scores into intervals with coverage guarantees under exchangeability~\cite{angelopoulos2023,lei2018}, and cross-conformal variants reuse all data for calibration at the cost of a weaker guarantee~\cite{vovk2015cross}. Referral of uncertain cases can improve the accuracy on the cases that are kept~\cite{leibig2017}; in a fundus-to-OCT setting a referred eye simply receives an OCT scan.

\section{Materials and Methods}\label{sec:mm}
\subsection{Data and Data Flow}\label{sec:data}
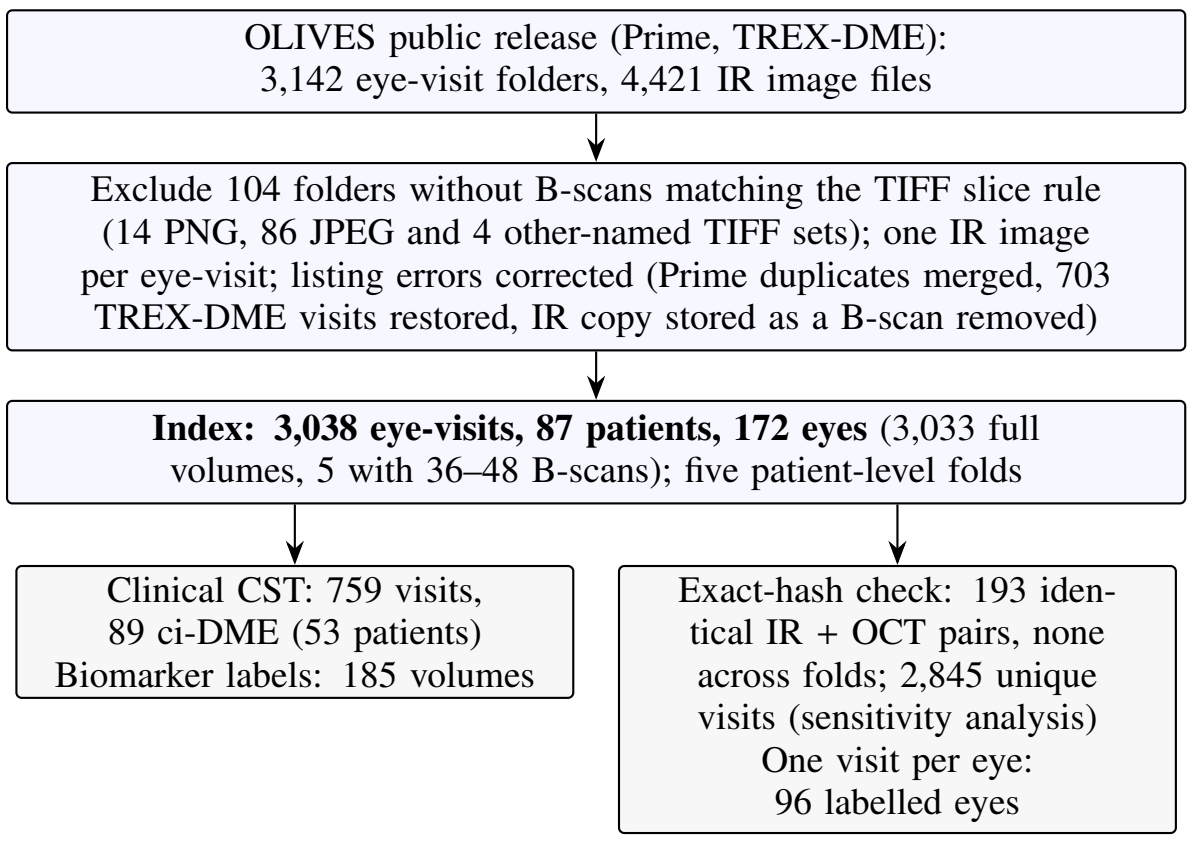
\begin{figure}[!t]
\centering
\begin{tikzpicture}[node distance=3.2mm, every node/.style={font=\scriptsize, align=center}, box/.style={draw, rounded corners=1pt, inner sep=2.5pt, text width=0.86\columnwidth, fill=blue!3}, side/.style={draw, rounded corners=1pt, inner sep=2pt, text width=0.40\columnwidth, fill=gray!6}, arr/.style={-{Stealth[length=1.6mm]}, thin}]
\node[box] (a) {OLIVES public release (Prime, TREX-DME): 3,142 eye-visit folders, 4,421 IR image files};
\node[box, below=of a] (b) {Exclude 104 folders without B-scans matching the TIFF slice rule (14 PNG, 86 JPEG and 4 other-named TIFF sets); one IR image per eye-visit; listing errors corrected (Prime duplicates merged, 703 TREX-DME visits restored, IR copy stored as a B-scan removed)};
\node[box, below=of b] (c) {\textbf{Index: 3,038 eye-visits, 87 patients, 172 eyes} (3,033 full volumes, 5 with 36--48 B-scans); five patient-level folds};
\node[side, below=4mm of c, xshift=-0.225\columnwidth] (d) {Clinical CST: 759 visits, 89 ci-DME (53 patients)\\ Biomarker labels: 185 volumes};
\node[side, below=4mm of c, xshift=0.225\columnwidth] (e) {Exact-hash check: 193 identical IR + OCT pairs, none across folds; 2,845 unique visits (sensitivity analysis)\\ One visit per eye: 96 labelled eyes};
\draw[arr] (a) -- (b); \draw[arr] (b) -- (c); \draw[arr] (c.south) ++(-0.225\columnwidth,0) -- (d.north); \draw[arr] (c.south) ++(0.225\columnwidth,0) -- (e.north);
\end{tikzpicture}
\caption{Data flow from the public OLIVES release to the index and the analysis sets.}
\label{fig:flow}
\end{figure}

OLIVES~\cite{prabhushankar2022olives} contains Spectralis OCT volumes (49 B-scans over $6\times6$\,mm) and the paired IR images of patients from two clinical trials, Prime and TREX-DME. The OLIVES article reports 1,268 IR images of 96 eyes~\cite{prabhushankar2022olives}. The public release contains more data: IR images and OCT volumes for every visit of both trials, including visits without clinical labels and visits filed under more than one TREX-DME arm. The 759 visits with clinical CST used here come from exactly 96 eyes, the number of eyes in the article, but the image count of the article could not be reconciled with the release files. The index was therefore derived directly from the release (Fig.~\ref{fig:flow}). The release contains 3,142 eye-visit folders with 4,421 IR image files; 1,279 folders contain more than one IR file, and one IR image is used per eye-visit. Of the 3,142 folders, 104 hold no B-scans that match the TIFF slice naming used for the volumes (14 hold PNG sets, 86 JPEG sets and 4 TIFF sets with other names) and were excluded; their content was not inspected further. Where a folder holds two IR images (1,279 folders), the first in file-name order is used. The remaining 3,038 eye-visits (3,033 with a full volume and five with 36 to 48 B-scans) of 87 patients and 172 eyes form the index; 24 visits carry the eye labels ``OD 2'' or ``OS 2'', which are second acquisitions of an already counted eye. During index construction, three errors of the public file listing were corrected before any experiment: duplicated Prime records were merged, 703 TREX-DME visits that a file-name pattern had dropped were restored, and an IR image stored as one B-scan of each TREX-DME volume was removed.

All IR images and OCT volumes of the index were then compared by exact hash. There are 193 pairs of eye-visits whose IR image and OCT volume are both identical; 136 of them are the same visit filed under two TREX-DME arms, and 12 pairs carry different patient identifiers. Removing one member of each pair leaves 2,845 unique eye-visits. All twelve cross-identifier pairs involve the same two TREX-DME identifiers, whose visits all lie in one fold. No pair crosses a fold boundary, so no duplicate links training and test data. The main results use all 3,038 visits, including the duplicates; the de-duplicated set is used as a sensitivity analysis (Section~\ref{sec:audit}).

Clinical CST from the trial sheets is available for 759 visits, of which 89 are centre-involving DME (ci-DME, $\text{CST}\ge300\um$; 11.7\%) from 53 patients. B-scan biomarker labels by the OLIVES graders exist for 185 volumes and are used for the nine biomarkers with a B-scan prevalence of at least 3\%: disruption of the ellipsoid zone (EZ), intraretinal hemorrhages, intraretinal hyper-reflective foci, partially attached vitreous face (PAVF), fully attached vitreous face (FAVF), preretinal tissue or hemorrhage, vitreous debris, diffuse retinal thickening or macular edema (DRT/ME) and intraretinal fluid (IRF). The two trials differ strongly. Prime contributes 653 labelled visits of 40 patients with 21 ci-DME visits (3.2\%), whereas TREX-DME contributes 106 visits of 47 patients with 68 ci-DME visits (64\%).

\begin{figure}[!htb]
\centering
\includegraphics[width=\columnwidth]{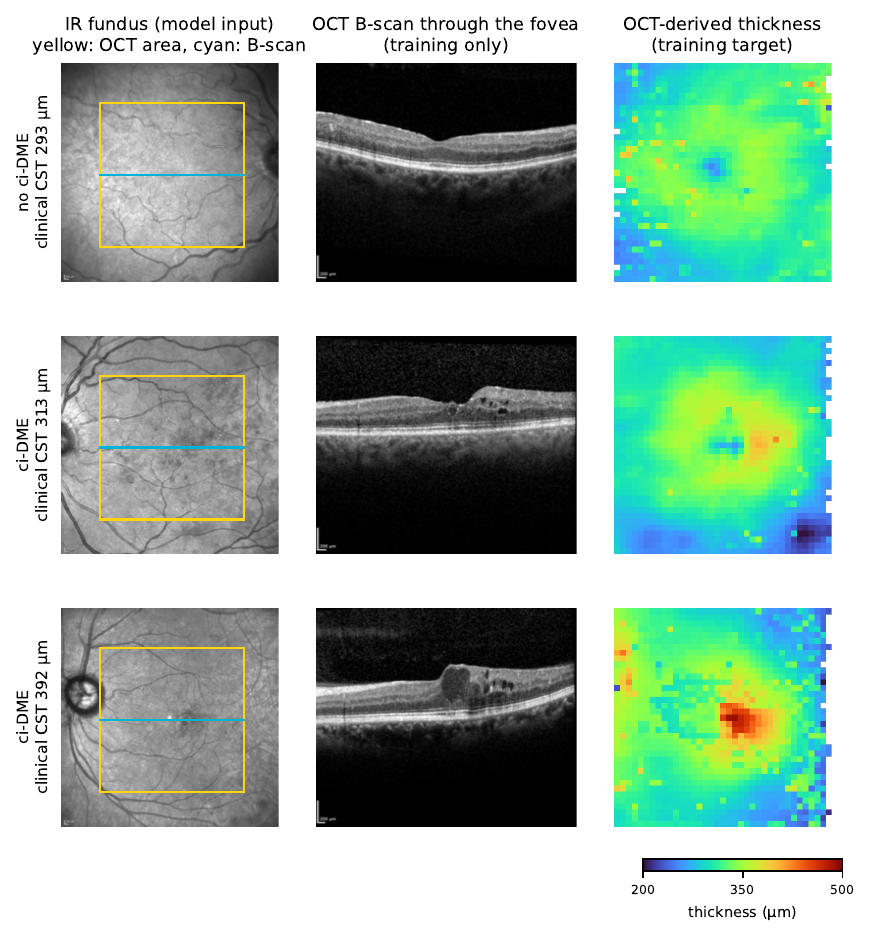}
\caption{OLIVES visits without and with ci-DME. The IR image is the only model input. The B-scan and the OCT-derived thickness map are used for training only; the maps shown are the original v1 targets.}
\label{fig:data}
\end{figure}

The unit of analysis is the eye-visit, referred to as a visit in the rest of the paper; most patients contribute several visits and both eyes. The five folds split patients, not visits. For test fold $k$, fold $k{+}1$ serves for validation and the remaining three for training, so every visit is predicted out of fold exactly once and all visits of a patient stay in one fold. An analysis with one visit per eye is reported in addition (Section~\ref{sec:audit}). Table~\ref{tab:data} lists every data source and its use, and Fig.~\ref{fig:data} shows example visits.

\begin{table}[!t]
\centering
\caption{Data and its use (patient-level splits). The thickness networks are trained on OCT-derived targets. Twelve of the fifteen averaged networks also use the grader biomarker labels; a version without these labels is reported in Section~\ref{sec:design}. Clinical CST calibrates the CST read-out on validation folds and evaluates it on test folds. \hybrid\ additionally uses clinical labels inside the training folds.}
\label{tab:data}
\scriptsize\setlength{\tabcolsep}{3pt}
\begin{tabular}{>{\raggedright\arraybackslash}p{2.6cm}r>{\raggedright\arraybackslash}p{3.8cm}}
\toprule
Data (source) & Visits & Use; labels \\
\midrule
IR image + OCT volume (OLIVES, index) & 3,038 & training and test; OCT-derived thickness map \\
Clinical CST (trial sheets) & 759 & linear calibration (validation folds), evaluation (test folds), \hybrid; CST, ci-DME (89 positive) \\
B-scan biomarker labels (OLIVES graders) & 185 vol. & biomarker heads of 12 networks, biomarker evaluation; 9 biomarkers per B-scan \\
\bottomrule
\end{tabular}
\end{table}

\subsection{OCT-Derived Thickness Targets}\label{sec:targets}
OLIVES provides no thickness maps, so a target was extracted from every volume without manual boundaries. Each B-scan ($496\times504$ pixels) is smoothed with an anisotropic Gaussian. For every A-scan, the inner limiting membrane (ILM) is the first depth at which the intensity rises above the vitreous noise level and stays high for 12 pixels; the noise level is the median of the top rows plus 30\% of the dynamic range, and the persistence test skips the thin posterior hyaloid membranes that are frequent in edematous eyes. The retinal pigment epithelium is located as the deepest strong ridge of the second vertical derivative below the ILM, computed on an image smoothed more strongly along the B-scan, and Bruch's membrane (BM) is placed four pixels below it, following the Spectralis definition of retinal thickness from ILM to BM. Both boundaries are cleaned along the B-scan with a running median, and outlier columns are interpolated. The thickness $(\text{BM}-\text{ILM})\times3.87\um$ per pixel is averaged 4:1 along the B-scan to a $49\times126$ map and resampled to a $56\times56$ grid on the $224\times224$ IR image inside the Spectralis cube box, with a mask $\Omega$ of valid cells. The central 1\,mm of this target agrees with the clinical CST, which comes from the device segmentation, at $r=0.824$ with an error of 23.8\um\ (ci-DME AUROC 0.981); this agreement approximately bounds the accuracy that a fundus model trained on these targets can reach.

Because OLIVES has no manual boundaries, the extractor was scored on the Duke DME set~\cite{chiu2015kernel}, which has 110 B-scans of 10 patients with ILM and BM drawn by two graders. Against the first grader, this original extractor (v1) has errors of 8.7\um\ (ILM) and 9.0\um\ (BM) and a total-thickness error of 15.8\um, whereas the second grader differs from the first by 4.9, 4.9 and 6.8\um\ (Table~\ref{tab:duke}). The v1 targets are therefore not at the level of a second grader. A graph-search refinement was developed afterwards: it finds the minimum-cost path of the vertical intensity gradient in a band around the rule-based boundary, with at most two pixels of movement per column, a sub-pixel parabolic peak and a five-column median. With a fixed band (v2) and with settings chosen by leave-one-subject-out selection (v3), the errors fell to 5.3/5.3/7.8\um\ and 4.8/5.0/7.3\um, which is at the level of the second grader for ILM and BM but not for the total thickness.

All methods were first trained and tested on v1 and then retrained on v3 with the same recipes, folds and seeds. As fixed in the protocol before the v3 runs, the main tables (Tables~\ref{tab:main}--\ref{tab:ext1}) use v3; the v1 versions are given in Supplementary Tables S3--S5. The secondary analyses (Sections~\ref{sec:audit}, \ref{sec:design}--\ref{sec:unc}, \ref{sec:region} and \ref{sec:cohort}, except Table~\ref{tab:abl3}) were completed on v1 before the v3 runs and are reported on v1. The external validation (Table~\ref{tab:ext}) uses the v3 models. The captions of the result tables and figures state the targets used.

The predicted CST is read in the central 1\,mm disc of the OCT cube, which is the Spectralis fixation point, and calibrated linearly on the validation fold, $\widehat{\text{CST}}=a\,\overline{\mu}_D+b$, using the clinical CST of the validation visits. ci-DME is predicted when $\widehat{\text{CST}}\ge300\um$.

\subsection{Evaluated Networks}\label{sec:net}
\begin{figure*}[!tb]
\centering
\includegraphics[width=\textwidth]{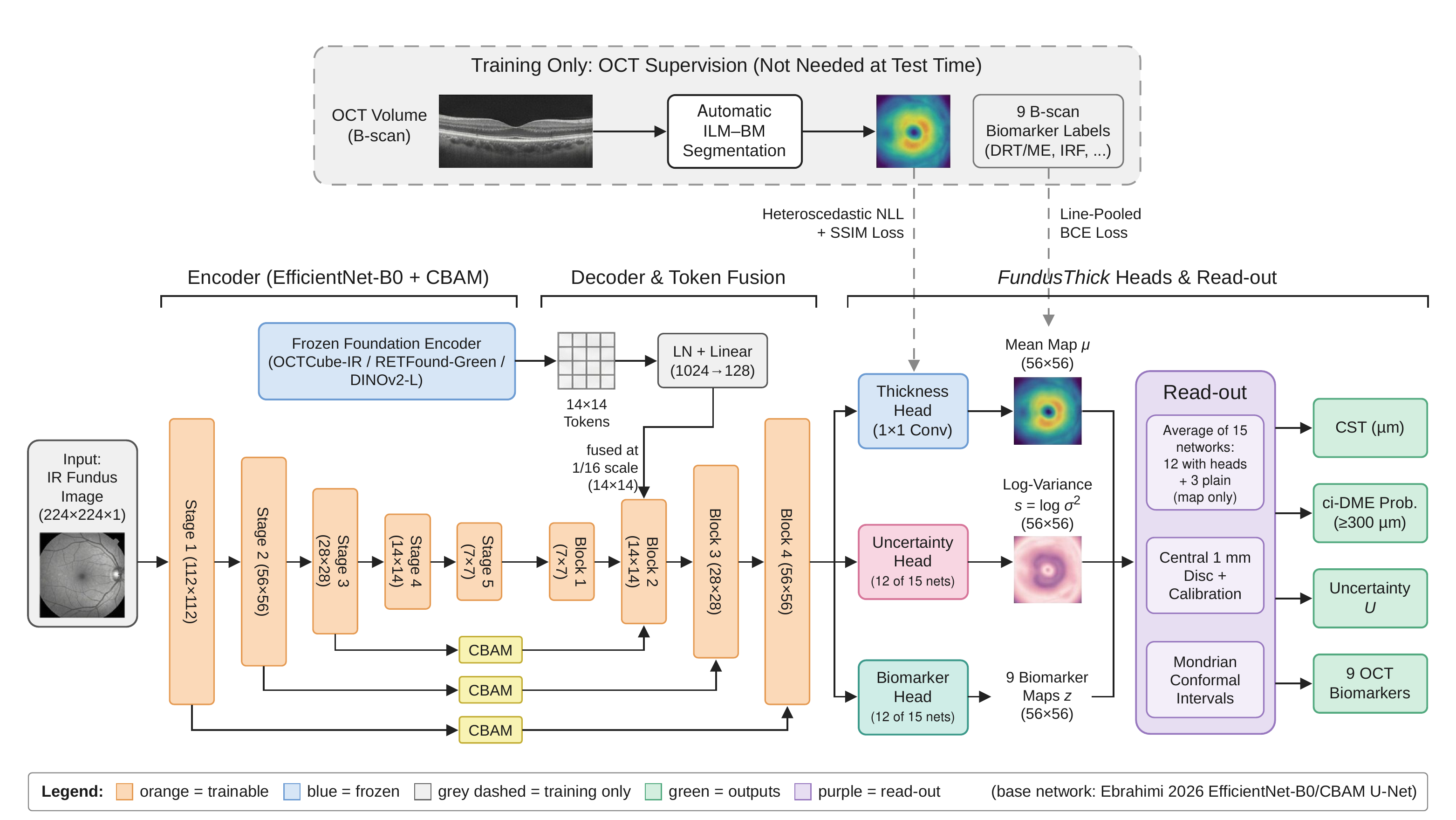}
\caption{Evaluated network. OCT supervision (top) is used in training only; at test time the IR image is the only input. The base network is the EfficientNet-B0/CBAM U-Net of Ebrahimi~\cite{ebrahimi2026}; three $1\times1$ heads output the thickness map, its log-variance and nine biomarker maps. Frozen foundation-model tokens fused at 1/16 scale are a tested option that did not improve accuracy (Section~\ref{sec:design}). The read-out averages fifteen networks (five variants $\times$ three seeds); the three plain Ebrahimi networks among them have no uncertainty or biomarker heads (Section~\ref{sec:net}). The CST is read in the calibrated central 1\,mm disc, and Mondrian conformal calibration gives the intervals (Section~\ref{sec:ens}).}
\label{fig:arch}
\end{figure*}

All thickness networks except DeepRT share the U-Net of Ebrahimi~\cite{ebrahimi2026} (Fig.~\ref{fig:arch}): an ImageNet-initialised EfficientNet-B0 encoder~\cite{tan2019efficientnet} with five stages ($112\to7$ pixels), CBAM channel and spatial attention~\cite{woo2018cbam} on the three shallower skip connections, and a four-block decoder from $7\times7$ to $56\times56$. Three $1\times1$ convolutions return the mean thickness $\mu$, the log-variance $s=\log\sigma^2$ and nine biomarker logit maps $z$.

A convolutional encoder trained on 87 patients may capture mainly local texture, whereas foundation models trained on millions of images encode global retinal context. To test whether this context helps, the patch tokens of a frozen vision transformer $\phi$ can be added. They form a $14\times14$ grid that matches the stride-16 level of the decoder; each token is normalised and projected,
\begin{equation}
t_{ij}=W\,\mathrm{LN}\big(\phi(x)_{ij}\big),\qquad W\in\mathbb{R}^{128\times D},
\end{equation}
and the resulting map is concatenated with the stride-16 skip feature and the decoder feature in the second decoder block. $\phi$ is kept frozen and its tokens are cached, which keeps the number of trainable parameters and the training cost close to those of the base U-Net. Four token sources were used: the IR branch of OCTCube~\cite{liu2024octcube} as published, the same branch after contrastive alignment with OCT on the training folds of each split (so that the tokens of fold $k$ come from an encoder that never saw its patients), RETFound-Green~\cite{engelmann2025green} and DINOv2-L~\cite{oquab2024dinov2}.

The following configurations are evaluated. \ftbase\ is the U-Net with the heteroscedastic and biomarker heads and no tokens. \ftoct\ adds the OCT-aligned OCTCube tokens, and \ftmulti\ concatenates the tokens of three sources in one network and is the single network adopted by the validation rule (``\modelname, single network'' in the tables). \modelname\ is the average of the calibrated CST of fifteen networks: three seeds of the plain Ebrahimi network, trained with its original MSE/SSIM loss and without uncertainty or biomarker heads, and three seeds of each of the four token variants with both heads. Three of the fifteen networks are therefore the unchanged baseline; the average of the twelve token networks alone is reported as ``\modelname, token networks only''. \hybrid\ stacks a ridge regressor for the CST and a logistic model for ci-DME on the global IR embedding, the averaged CST and map features (ring means, central $\sigma$ and volume biomarker probabilities). It uses clinical labels and is fitted with patient-grouped cross-validation inside the training folds, so its predictions are also out of fold.

\subsection{Training Objectives}\label{sec:loss}
Thickness is normalised as $(\tau-280)/60$, constants close to the target statistics (mean 326\um, SD 66\um) that were fixed before training. The map is trained with a heteroscedastic Gaussian negative log-likelihood~\cite{kendall2017} and a structural term, weighted 0.4 and 0.6 as in the MSE/SSIM loss of the baseline~\cite{ebrahimi2026},
\begin{equation}
\mathcal{L}_{\text{th}}=0.4\,\frac{1}{|\Omega|}\sum_{p\in\Omega}\Big[\tfrac12 e^{-s_p}(\mu_p-\tau_p)^2+\tfrac12 s_p\Big]+0.6\,\big(1-\mathrm{SSIM}(\mu,\tau)\big).
\end{equation}
The first term allows the network to lower the cost of a residual by raising $s_p$ at the price of the penalty $\tfrac12 s_p$, so that $\sigma_p$ learns the expected error of each cell without an extra label (aleatoric uncertainty).

Biomarker labels refer to whole B-scans, while the network predicts a map. A B-scan corresponds to one horizontal line $\ell_b$ of the fundus grid, so the logit map of biomarker $c$ is pooled along that line with a log-mean-exp, a smooth maximum that is high when the finding is present anywhere on the line and still passes gradient to every cell:
\begin{equation}
\begin{gathered}
\hat{y}^{(c)}_b=\sigma\Big(\log\textstyle\sum_{p\in\ell_b}e^{z^{(c)}_p}-\log|\ell_b|\Big),\\
\mathcal{L}_{\text{bm}}=\textstyle\sum_{b,c}\mathrm{BCE}\big(\hat{y}^{(c)}_b,y^{(c)}_b\big).
\end{gathered}
\end{equation}
The total loss is $\mathcal{L}=\mathcal{L}_{\text{th}}+0.5\,\mathcal{L}_{\text{bm}}$, with the weight fixed before training. The biomarker term uses the grader labels of the 185 labelled volumes, so the networks with this term are not trained on OCT-derived targets alone. Training uses AdamW with a learning rate of $3\times10^{-4}$ and a batch size of 32 for up to 60 epochs, with early stopping after 10 epochs without improvement of the validation map error.

\subsection{Uncertainty and Interval Calibration}\label{sec:ens}
Each network with a variance head predicts a per-cell log-variance $s_p$ in normalised units, which gives a standard deviation $\sigma_p=60\,e^{s_p/2}\um$. For network $m$, let $c_m$ be its calibrated CST and $\sigma_m$ the arithmetic mean of $\sigma_p$ over the central $9\times9$ cells of the grid. With a cube of about 37 cells across 6\,mm, this square measures about 1.5\,mm and contains the 1\,mm disc of the CST read-out; the mean of the cell SDs, rather than their root mean square, was fixed before the results were seen, and the CST calibration slope $a$ is not applied to $\sigma_m$. The total uncertainty combines the aleatoric and the epistemic variance~\cite{lakshminarayanan2017},
\begin{equation}\label{eq:u}
U=\sqrt{\tfrac1{12}\textstyle\sum_{m\in\mathcal{T}}\sigma_m^2+\mathrm{Var}_{m=1}^{15}(c_m)},
\end{equation}
where $\mathcal{T}$ is the set of the twelve token networks, the only networks that predict a variance, and the epistemic term uses all fifteen CSTs.

$U$ defines the interval $\widehat{\text{CST}}\pm q\,U$. A Gaussian choice $q=1.96$ is valid only if $U$ is correctly scaled, so $q$ was estimated from data. For the visits of test fold $k$, $q$ is the 95\% quantile of the normalised residuals $|y-\widehat{\text{CST}}|/U$ of the labelled visits in the other four folds. Because fundus models under-estimate thick retinas, a single $q$ under-covers visits with thick retinas, and a Mondrian version fits $q$ separately in three bins of the predicted CST (below 280, 280--320 and above 320\um; 534, 138 and 87 visits), which are known at test time. The same calibration, global and Mondrian, was applied to every uncertainty score compared: a constant width, the spread (SD) of the fifteen calibrated CSTs, the spread of fifteen Ebrahimi seeds and $U$.

The residuals used to calibrate fold $k$ are out of fold for their own visits, but they come from models that were trained partly on patients of fold $k$, and visits of the same patient are correlated. The procedure is therefore closer to cross-conformal prediction~\cite{vovk2015cross} than to split conformal prediction, and the split-conformal coverage guarantee~\cite{lei2018,angelopoulos2023} does not formally apply. The coverage is therefore reported as an empirical result, overall, per fold and in subgroups.

\subsection{OCT Referral}\label{sec:refm}
Each visit is either decided by the model or referred to OCT. Visits are ranked by $U$ and the least certain share is referred; as baselines, visits are ranked by the predicted CST (thickest first) or by the distance of the predicted CST to 300\um. Referred visits count as correctly classified, because the OCT decides them, and kept visits that the model calls positive are also sent to OCT. The system sensitivity is the share of ci-DME visits that are either referred or detected among the kept visits, and policies are compared at the same total OCT burden, defined as the share of referred visits plus kept visits predicted positive.

\subsection{Compared Methods and Baselines}\label{sec:baselines}
Three published methods were trained on the same folds and targets. DeepRT~\cite{holmberg2020} used the architecture and optimiser settings of its public code and a $256\times256$ input, with the same augmentation, epoch budget and early stopping as all models. It received no further tuning and is therefore presented as a reference rather than a tuned competitor. The Varadarajan classifier~\cite{varadarajan2020}, an Inception-v3 with ci-DME and fluid outputs, needs ci-DME labels. It was trained in two ways: on the 759 visits with clinical labels, and on all 3,038 visits with labels derived from the OCT target (central CST $\ge300\um$), which gives it the same amount of training data as the thickness networks. In both versions the fluid outputs are trained with the grader labels of the 185 labelled volumes. The epoch was chosen on the validation-fold AUROC against the clinical label for the first version and against the OCT-derived label for the second. The Ebrahimi U-Net~\cite{ebrahimi2026} was trained with MSE and SSIM, as a single network and as an average of fifteen seeds. Two training-free baselines complete the comparison: the median clinical CST of the four non-test folds (263 to 265\um) predicted for every visit of the test fold, and, for the thickness maps, the mean target map of the training folds predicted for every visit of the test fold.

\subsection{Additional Analyses}\label{sec:addm}
Six analyses address specific questions. (i) The change from MSE to the heteroscedastic loss and the addition of the biomarker head were tested separately in a $2\times2$ design on the base U-Net (three seeds per arm). (ii) A version of \modelname\ without biomarker labels was built by retraining the twelve token networks with the biomarker weight set to zero and all other settings unchanged. The tokens were regenerated for this purpose and accepted only after 99.5--99.8\% of the visits reproduced the original test CST within 1\um. (iii) Input resolution ($448\times448$ instead of $224\times224$) and training-set size (25, 50 and 75\% of the training patients, drawn with a fixed seed; validation and test folds unchanged) were tested on \ftbase\ with one seed. (iv) Robustness was tested by perturbing the IR image of the test folds: shifts of $\pm10$ pixels, rotations of $\pm10^\circ$, Gaussian blur ($\sigma=1$ and 2 pixels) and JPEG compression at quality 30. The token networks use tokens cached from clean images, and re-encoding every perturbed image through three foundation models was not performed, so this test uses the three token-free members of \modelname. (v) The en-face thickened region was segmented with thresholds per ETDRS region instead of a single 300\um\ limit: for each fold, the threshold of a region is the mean plus two SD of the training-fold targets of visits without ci-DME. (vi) Results were recomputed with one visit per eye (the first labelled visit in time) and on the de-duplicated index.

\subsection{External Validation}\label{sec:extm}
All thickness models of Table~\ref{tab:ext} were tested without retraining or fine-tuning on the Harvard FairVision DR cohort~\cite{luo2026fairvision}, which provides one scanning-laser fundus image ($200\times200$ pixels) and one macular OCT cube ($128\times200\times200$) per patient from another clinical site and scan protocol. The plan, including all settings below, was fixed in the protocol before any prediction was computed. The OCT cube was placed at a fixed box of the fundus image (median of 300 training-split registrations), and the crop was scaled so that the box covers the same share of the input as the OLIVES cube box. The reference thickness was extracted from each cube with the v1 rule and the v3 refinement; because the axial scale is not released, it is given in pixels, so only correlation and ranking metrics are reported. Images with a mean grey level below 10 or more than 15\% invalid target cells were excluded. The intensity preprocessing (none or matching to the OLIVES statistics) was chosen once on the validation split; the 3,000 test images were scored once. The primary measure was the Pearson correlation between the uncalibrated predicted and the OCT-derived central thickness, with transfer declared if the lower 95\% bound exceeded 0.3. Secondary measures were the Spearman correlation, the per-image map correlation, the AUROC for the thickest decile (threshold: 90th percentile of the validation split) and the AUROC for vision-threatening DR, the only clinical label of the cohort.

\subsection{Evaluation Protocol and Statistics}\label{sec:protocol}
Every experiment was entered in a dated protocol log, with its data, model, metric and decision rule, before its test result was read; changes and amendments were logged with their reason, and unfavourable results are reported. Model choices (CST read-out, token source, network set, single model, uncertainty definition) were made on validation folds only. Because every patient lies in some validation fold, the choice of the model was also repeated in a nested way: for each test fold, six candidates (Ebrahimi single and fifteen seeds, \ftbase, \ftoct, \ftmulti, \modelname) were ranked by the Pearson correlation of the calibrated CST on the labelled visits of the other four folds, and the winner's predictions for the test fold were used. The ranking uses the out-of-fold predictions of the other four folds, but those predictions come from models whose training folds include the patients of the test fold, so the selection is not fully nested; as in the conformal calibration, this is a cross-fitting approximation.

Because trial membership alone separates ci-DME with an AUROC of 0.854, pooled AUROCs partly reflect the difference between the trials. The main comparison therefore reports AUROC, correlation and CST error within each trial, together with a trial-stratified AUROC (the visit-weighted mean of the two within-trial AUROCs); pooled values are given as secondary results. Discrimination is measured by the area under the receiver operating characteristic curve (AUROC) and the area under the precision--recall curve (AUPRC), and errors by the mean absolute error (MAE) and root mean square error (RMSE). Maps are also compared by the structural similarity index (SSIM) and the peak signal-to-noise ratio (PSNR), overall and in the rings of the Early Treatment Diabetic Retinopathy Study (ETDRS) grid (central 1\,mm, inner ring to 3\,mm, outer ring to 6\,mm). Agreement is measured by the intraclass correlation coefficient ICC(2,1)~\cite{shrout1979}, Lin's concordance correlation coefficient (CCC)~\cite{lin1989ccc} and Bland--Altman limits~\cite{blandaltman1986}; the ranking of errors by an uncertainty score is measured by the area under the risk--coverage curve (AURC). Differences are tested with a paired patient-cluster bootstrap, which respects the repeated visits of each patient, unlike the DeLong test~\cite{delong1988}; it uses 1000 resamples for intervals and 2000 for $p$-values. Where stated, a Holm correction is applied within the comparisons of one table; otherwise $p$-values are unadjusted and the comparisons are exploratory. The study is reported following TRIPOD+AI~\cite{collins2024tripodai}; the completed checklist is given in Supplementary Table S1.

\section{Results}\label{sec:res}
\subsection{Data Audit}\label{sec:audit}
The audit analyses use the v1 targets. On the de-duplicated index (2,845 visits), one labelled visit is removed, and all metrics of the compared methods change by at most 0.001 in AUROC and correlation and 0.1\um\ in CST error (\modelname: AUROC 0.943, $r$ 0.758, error 29.8\um\ on 758 visits). With one visit per eye (96 eyes of 87 patients, 59 with ci-DME), \modelname\ reached an AUROC of 0.970 (0.939 to 0.993), a correlation of 0.797 and an error of 66.9\um, against 0.970, 0.763 and 68.5\um\ for fifteen Ebrahimi seeds, 0.951 for a single Ebrahimi network, 0.869 for the Varadarajan classifier and 0.833 for DeepRT. The higher error reflects the higher share of thick retinas in this subset (59 of 96 eyes with ci-DME). Within trials the subsets are small (Prime: 40 eyes, 7 with ci-DME; TREX-DME: 56 eyes, only 4 without ci-DME); \modelname\ reached AUROCs of 0.939 and 0.885, and fifteen Ebrahimi seeds 0.909 and 0.894.

\subsection{Within-Trial Comparison}\label{sec:cmp}
Table~\ref{tab:main} gives the main comparison. Within both trials, the averages of fifteen networks were the most accurate thickness models, with trial-stratified AUROCs of 0.891 (\modelname) and 0.908 (Ebrahimi, seed average). In Prime, where most eyes are thin, the CST correlation is low for every model (0.27 to 0.41) and the constant median prediction has a smaller error (17.7\um) than any model (21.4 to 31.4\um). In TREX-DME, the models reduce the error of the constant prediction from 131.9\um\ to 64.4--77.2\um\ (DeepRT 104.6\um). The thickness models are therefore useful for ranking visits and for thick retinas, but not for measuring thin retinas. On v1, nested selection chose \modelname\ in all five folds, because it had the highest correlation on every set of four other folds, so the nested estimate equalled the reported one, with the caveat on nesting stated in Section~\ref{sec:protocol}.

The Varadarajan classifier reached a trial-stratified AUROC of 0.853 with clinical labels. With v3-derived labels on all 3,038 visits, it reached 0.904 (pooled 0.903), so part of its lower accuracy came from the smaller labelled training set. The variants of \modelname\ are compared in Table~\ref{tab:abl3}.

\begin{table*}[!tb]
\centering
\caption{Main comparison within each trial (refined v3 targets; OLIVES, out of fold, 759 labelled visits; Prime 653 visits with 21 ci-DME, TREX-DME 106 visits with 68 ci-DME). Stratified: visit-weighted mean of the two within-trial AUROCs. Pooled AUROC given for reference. Training labels: OCT = OCT-derived thickness targets; BM = grader biomarker labels; Clin.\ = clinical labels. All CST read-outs are calibrated linearly on validation folds with clinical CST. Varadarajan and \hybrid\ AUROCs use their ci-DME probabilities; for the constant median, AUROC 0.500 is the reference value. Variants of \modelname: Table~\ref{tab:abl3}. Best value per column in bold. 95\% CIs: Supplementary Table S2; original v1 targets: Supplementary Table S3.}
\label{tab:main}
\scriptsize\setlength{\tabcolsep}{3.5pt}
\begin{tabular}{llccccccccc}
\toprule
 & & \multicolumn{3}{c}{Prime} & \multicolumn{3}{c}{TREX-DME} & & \\
\cmidrule(lr){3-5}\cmidrule(lr){6-8}
Model & Training labels & AUROC & $r$ & MAE (\ensuremath{\upmu}m) & AUROC & $r$ & MAE (\ensuremath{\upmu}m) & Stratified AUROC & Pooled AUROC \\
\midrule
Constant median & -- & 0.500 & -- & \textbf{17.7} & 0.500 & -- & 131.9 & 0.500 & 0.500 \\
DeepRT~\cite{holmberg2020} (reference) & OCT & 0.766 & 0.268 & 31.4 & 0.785 & 0.474 & 104.6 & 0.769 & 0.803 \\
Varadarajan~\cite{varadarajan2020} & Clin.\ (759) & 0.870 & -- & -- & 0.752 & -- & -- & 0.853 & 0.891 \\
Varadarajan~\cite{varadarajan2020} & OCT-derived label (3,038) & \textbf{0.919} & -- & -- & 0.811 & -- & -- & 0.904 & 0.903 \\
Ebrahimi~\cite{ebrahimi2026}, single & OCT & 0.835 & 0.356 & 23.3 & 0.852 & 0.657 & 77.2 & 0.837 & 0.913 \\
Ebrahimi~\cite{ebrahimi2026}, seed average & OCT & 0.914 & 0.379 & 21.4 & 0.874 & 0.699 & 74.7 & \textbf{0.908} & \textbf{0.944} \\
\midrule
\modelname & OCT + BM & 0.891 & 0.374 & 23.3 & \textbf{0.889} & 0.769 & 67.0 & 0.891 & 0.938 \\
\hybrid & OCT + BM + Clin. & 0.892 & \textbf{0.407} & 27.4 & 0.882 & \textbf{0.789} & \textbf{64.4} & 0.890 & 0.910 \\
\bottomrule
\end{tabular}
\end{table*}

\subsection{Pooled Results, Baselines and Agreement}\label{sec:pooled}
\begin{figure*}[!tb]
\centering
\includegraphics[height=0.30\textwidth]{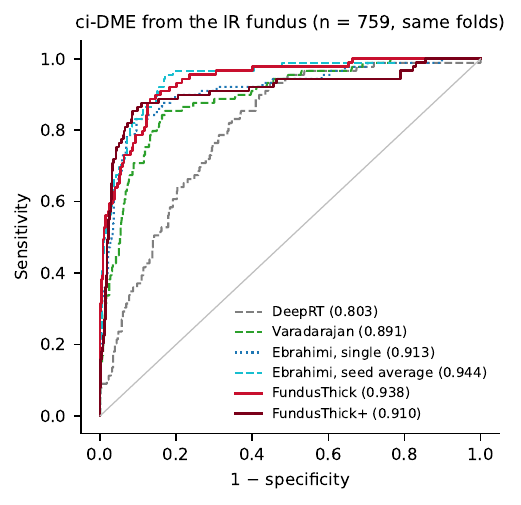}\hfill
\includegraphics[height=0.30\textwidth]{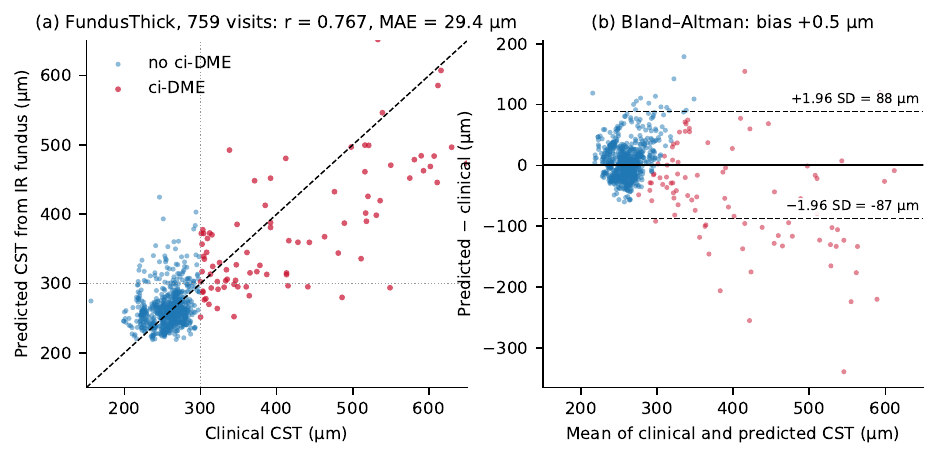}
\caption{Left: pooled ci-DME ROC curves on the same visits; dashed and dotted lines are published methods trained under the same protocol. Right: \modelname\ against the clinical CST and Bland--Altman plot (bias $+0.5\um$, limits $-87$ to $+88\um$). Refined (v3) targets.}
\label{fig:roc}
\end{figure*}

Table~\ref{tab:pooled} gives the pooled results, and Fig.~\ref{fig:roc} shows the ROC curves and the agreement with the clinical CST. \modelname\ was better than DeepRT on every measure ($p<0.001$) and better than the Varadarajan classifier with clinical labels in AUROC ($+0.047$, 0.014 to 0.087; Holm-adjusted $p=0.036$). Against a single Ebrahimi network, the differences in AUROC ($+0.025$, $-0.001$ to 0.054) and correlation ($+0.048$, $-0.007$ to 0.107) were not significant. An average of fifteen Ebrahimi seeds performed as well as \modelname\ (AUROC $-0.006$, $-0.018$ to $0.006$; correlation $+0.018$, $-0.006$ to 0.039). Averaging alone helped: fifteen Ebrahimi seeds were better than a single Ebrahimi network in AUROC ($+0.031$, 0.001 to 0.064), and \modelname\ was better than its adopted single network in correlation and error ($+0.040$ and $-4.4\um$; Holm-adjusted $p\le0.03$). Among the tested U-Net variants, model averaging therefore mattered more than the architectural additions. The large gap between DeepRT and the U-Nets shows, however, that the choice of the base architecture does matter.

The constant median prediction has a pooled error of 33.7\um, 4.3\um\ above \modelname. Above 400\um, however, its error is about 270\um, against 113\um\ for \modelname. The Bland--Altman limits of $-87$ to $+88\um$ are too wide for measuring a single eye, so the model is suited to ranking and triage rather than to replacing an OCT measurement. For the thickness maps, the mean training map has an error of 41.6\um, against 31.1\um\ for \modelname, with larger gains in the central subfield (60.1 against 42.4\um; Table~\ref{tab:ext1}). DeepRT, run with its public settings, did not improve on this baseline (43.4\um), consistent with its low CST correlation; it is therefore treated only as a reference. \hybrid, which also uses clinical labels, had the highest agreement (ICC 0.764) and the lowest error above 400\um\ (91.9\um), but on v3 its pooled AUROC (0.910) and error (32.5\um) were not better than those of \modelname.

A single cut-off of 300\um\ was used because OLIVES does not record sex, whereas the Spectralis cut-offs differ by sex (about 305\um\ for women and 320\um\ for men). With ci-DME labelled and predicted at 305\um\ (79 positive visits) or 320\um\ (68), \modelname\ reached a sensitivity and specificity of 75.9 and 90.9\% or 67.6 and 93.9\%, against 78.7 and 89.4\% at 300\um, and its AUROC changed by less than 0.01 (0.938, 0.941, 0.944). The ranking of visits does not depend on the cut-off; only the operating point moves.

\begin{table*}[!tb]
\centering
\caption{Pooled results on the same visits (refined v3 targets; 759 labelled visits, 89 ci-DME from 53 patients). Sensitivity and specificity at $\widehat{\text{CST}}\ge300\um$ (Varadarajan: $p\ge0.5$). Best value per column in bold.}
\label{tab:pooled}
\scriptsize\setlength{\tabcolsep}{4pt}
\begin{tabular}{lccccccc}
\toprule
 & \multicolumn{2}{c}{CST} & \multicolumn{4}{c}{ci-DME} \\
\cmidrule(lr){2-3}\cmidrule(lr){4-7}
Model & $r$ [95\% CI] & MAE (\ensuremath{\upmu}m) & AUROC [95\% CI] & AUPRC & \makecell{Sens @\\90\% spec} & \makecell{Sens / Spec\\(\%)} \\
\midrule
Constant median & -- & 33.7 & 0.500 & 0.117 & -- & 0 / 100 \\
DeepRT~\cite{holmberg2020} & 0.361 [0.261, 0.469] & 41.7 & 0.803 [0.720, 0.873] & 0.357 & 37.1 & 64.0 / 78.8 \\
Varadarajan~\cite{varadarajan2020} & -- & -- & 0.891 [0.846, 0.929] & 0.596 & 70.8 & 75.3 / 87.8 \\
Ebrahimi~\cite{ebrahimi2026}, single & 0.719 [0.631, 0.800] & 30.8 & 0.913 [0.862, 0.960] & 0.705 & 83.1 & 78.7 / 92.8 \\
Ebrahimi~\cite{ebrahimi2026}, seed average & 0.749 [0.667, 0.816] & \textbf{28.8} & \textbf{0.944} [0.913, 0.973] & 0.757 & 83.1 & 78.7 / 93.0 \\
\midrule
\modelname & 0.767 [0.677, 0.840] & 29.4 & 0.938 [0.904, 0.971] & \textbf{0.762} & 78.7 & 78.7 / 89.4 \\
\hybrid & \textbf{0.771} [0.693, 0.833] & 32.5 & 0.910 [0.856, 0.956] & 0.702 & \textbf{86.5} & 86.5 / 84.2 \\
\bottomrule
\end{tabular}
\end{table*}

\begin{table*}[!tb]
\centering
\caption{Map quality and CST agreement. Refined (v3) targets. Map: all test visits with at least 500 valid target cells ($n=3{,}014$). Centre, inner, outer: MAE per ETDRS ring. CST agreement: the 759 labelled visits. Errors in \ensuremath{\upmu}m. \hybrid\ predicts no map. Best value per column in bold.}
\label{tab:ext1}
\scriptsize\setlength{\tabcolsep}{4pt}
\begin{tabular}{lccccccccccc}
\toprule
 & \multicolumn{7}{c}{Thickness map} & \multicolumn{4}{c}{CST agreement} \\
\cmidrule(lr){2-8}\cmidrule(lr){9-12}
Model & RMSE & MAE & SSIM & PSNR & Centre & Inner & Outer & ICC & CCC & RMSE & MAE $>$400 \\
\midrule
Mean training map & 53.1 & 41.6 & 0.54 & 19.8 & 60.1 & 41.4 & 40.6 & -- & -- & -- & -- \\
DeepRT~\cite{holmberg2020} & 55.8 & 43.4 & 0.43 & 19.3 & 61.3 & 47.4 & 40.9 & 0.286 & 0.286 & 66.1 & 205.8 \\
Ebrahimi~\cite{ebrahimi2026} & 43.9 & 32.9 & 0.60 & 21.7 & 44.3 & 31.9 & 32.4 & 0.705 & 0.705 & 49.1 & 124.8 \\
Ebrahimi, seed average & 42.5 & 31.7 & \textbf{0.61} & 22.0 & 42.6 & 30.1 & 31.3 & 0.727 & 0.727 & 46.4 & 127.2 \\
\modelname & \textbf{41.9} & \textbf{31.1} & \textbf{0.61} & \textbf{22.1} & \textbf{42.4} & \textbf{29.7} & \textbf{30.7} & 0.740 & 0.740 & \textbf{44.8} & 113.4 \\
\hybrid & -- & -- & -- & -- & -- & -- & -- & \textbf{0.764} & \textbf{0.763} & 45.9 & \textbf{91.9} \\
\bottomrule
\end{tabular}
\end{table*}

\subsection{External Validation}\label{sec:ext}
Of the 3,000 FairVision test images, 222 had a dark fundus image and 3 an invalid OCT target, leaving 2,775. The transfer criterion was not met (Table~\ref{tab:ext}): the predicted and OCT-derived central thickness of \modelname\ correlated at $r=0.121$ (0.074 to 0.165), and the thickest decile was detected with an AUROC of 0.660. The per-image map correlation was higher (0.393), which shows that the predicted maps keep the coarse shape of the macula but not the thickness of the individual eye. The Ebrahimi seed average gave the same picture ($r$ 0.107, map $r$ 0.406), and DeepRT carried no information ($r=-0.022$). The v1 models gave the same result (\modelname\ $r$ 0.132). Vision-threatening DR was detected near chance level (AUROC 0.51 to 0.56), as expected for a label that is not defined by central thickness.

\begin{table*}[!tb]
\centering
\caption{External validation on FairVision (refined v3 targets; test split, scored once; 2{,}775 of 3{,}000 images after the pre-specified exclusions; 269 in the thickest decile, 213 with vision-threatening DR). Central thickness from the uncalibrated read-out against the OCT-derived central thickness; 95\% bootstrap CIs. The two Ebrahimi rows have the same $r$ and interval only after rounding ($r=0.1069$ and 0.1068).}
\label{tab:ext}
\scriptsize\setlength{\tabcolsep}{3pt}
\begin{tabular}{lccccc}
\toprule
Model & $r$ [95\% CI] & Spearman & Map $r$ & \makecell{AUROC\\thickest decile} & \makecell{AUROC\\VT-DR} \\
\midrule
DeepRT~\cite{holmberg2020} & $-0.022$ [$-0.059$, 0.015] & $-0.014$ & 0.037 & 0.514 & 0.511 \\
Ebrahimi~\cite{ebrahimi2026}, single & 0.107 [0.062, 0.151] & 0.081 & 0.387 & 0.655 & 0.551 \\
Ebrahimi~\cite{ebrahimi2026}, seed average & 0.107 [0.062, 0.151] & 0.082 & 0.406 & 0.658 & 0.542 \\
\modelname & 0.121 [0.074, 0.165] & 0.079 & 0.393 & 0.660 & 0.559 \\
\bottomrule
\end{tabular}
\end{table*}
\subsection{Design Factors}\label{sec:design}
Table~\ref{tab:twobytwo} separates the two changes from the Ebrahimi network to \ftbase. Replacing MSE by the heteroscedastic likelihood did not reduce accuracy (three-seed average: AUROC 0.946 against 0.941, correlation 0.744 against 0.733), whereas adding the biomarker head did, with both losses (correlation 0.690 and 0.697). Without the biomarker head, the heteroscedastic network was better than \ftbase\ in AUROC ($+0.020$, 0.006 to 0.035). The accuracy loss reported for \ftbase\ therefore comes from the biomarker head and not from the uncertainty loss.

Removing the biomarker term from the twelve token networks did not reduce accuracy (Table~\ref{tab:abl3}). On v3, ``\modelname, without biomarker labels'' was slightly better than \modelname\ in AUROC (0.946 against 0.938; $+0.008$, 0.001 to 0.016) and error (28.0 against 29.4\um; $-1.5$, $-3.1$ to $-0.1$); on v1 the two were equal (AUROC 0.942 against 0.943). The adopted model was not changed after this result. The thickness and ci-DME results thus require no grader labels; the biomarker heads provide an additional output but do not improve the thickness.

\begin{table*}[!tb]
\centering
\caption{Variants of \modelname\ (refined v3 targets, 759 labelled visits). Token networks only: the twelve token networks without the three plain Ebrahimi networks. Without biomarker labels: the twelve token networks retrained without the biomarker term.}
\label{tab:abl3}
\scriptsize\setlength{\tabcolsep}{4pt}
\begin{tabular}{llcccc}
\toprule
Model & Labels & Stratified AUROC & Pooled AUROC & $r$ & MAE (\ensuremath{\upmu}m) \\
\midrule
\modelname & OCT + BM & 0.891 & 0.938 & 0.767 & 29.4 \\
\modelname, token networks only & OCT + BM & 0.891 & 0.937 & 0.767 & 29.9 \\
\modelname, single network & OCT + BM & 0.858 & 0.915 & 0.728 & 33.8 \\
\modelname, without biomarker labels & OCT & 0.902 & 0.946 & 0.778 & 28.0 \\
\bottomrule
\end{tabular}
\end{table*}

\begin{figure*}[!tb]
\centering
\includegraphics[width=\textwidth]{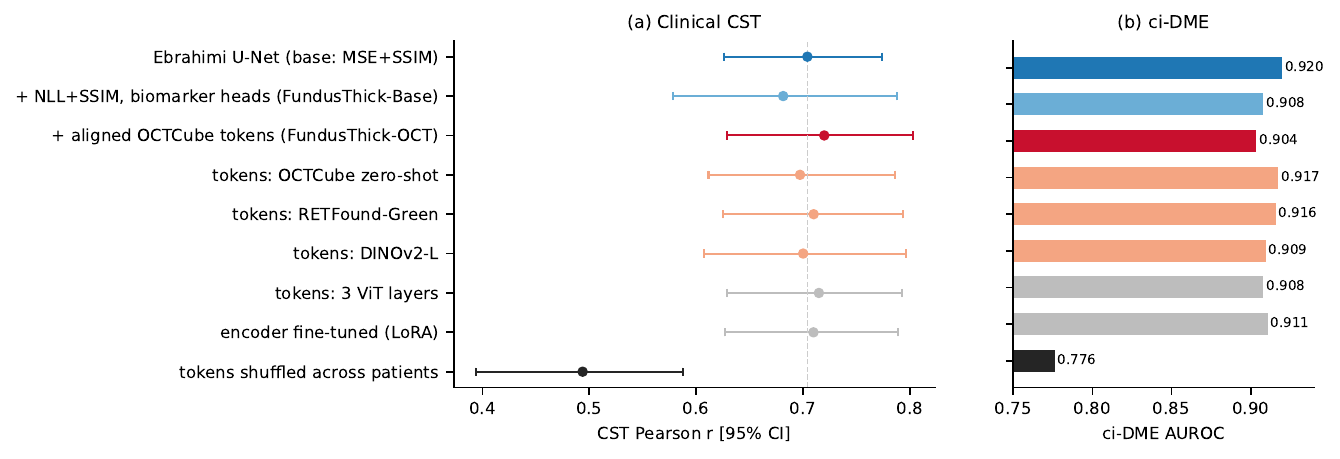}
\caption{Single-model ablation on the same folds (original v1 targets). The OCT-aligned-token row is \ftoct\ (CST $r$ 0.720, ci-DME AUROC 0.904); the adopted single network (\modelname, single network; $r$ 0.730, AUROC 0.911) is reported in Supplementary Table S4; Table~\ref{tab:abl3} gives its values on the refined v3 targets ($r$ 0.728, AUROC 0.915). Blue: base network and loss change. Red: OCT-aligned tokens. Orange: other token sources. Grey: variants rejected by the validation rule. Black: tokens shuffled at test time.}
\label{fig:abl}
\end{figure*}

The single-model ablation is summarised in Fig.~\ref{fig:abl}. OCT-aligned tokens raised the correlation of \ftbase\ from 0.681 to 0.720 without raising the ci-DME AUROC (0.904 against 0.908 for \ftbase\ and 0.920 for the Ebrahimi U-Net), and the four token sources stayed within 0.023 of each other in correlation and 0.014 in AUROC. Multi-layer tokens, low-rank adaptation (LoRA) of the encoder and a $\beta$-NLL loss~\cite{seitzer2022} were not adopted by the validation rule. Shuffling tokens across patients at test time lowered the correlation to 0.494, so the trained networks use the token content, yet gain no accuracy from it over the base network. Model averaging made the largest difference: against FundusThick-OCT alone, the average of the five variants lowered the CST error by 2.1\um\ (33.3 to 31.2\um) and raised the AUROC by 0.032 (0.904 to 0.936), and three seeds per variant added 0.018 in correlation.

Table~\ref{tab:reslc} reports resolution and training-set size for \ftbase\ (one seed). A $448\times448$ input changed the AUROC by $-0.011$ ($-0.045$ to $0.022$) and the error by $-2.2\um$ ($-5.9$ to $1.8$), so the higher resolution brought no clear gain. With 25\% of the training patients, correlation and AUROC were lowest (0.559 and 0.870), while the 50 and 75\% points did not differ from the full set within their confidence intervals and were not monotone. Performance therefore falls with fewer patients, but with one seed and 87 patients no plateau can be established, and the relative importance of image information, resolution and sample size cannot be separated with these data.

\begin{table}[!t]
\centering
\caption{Loss and biomarker head tested separately on the base U-Net (original v1 targets; three seeds per arm; average of the three seeds; 759 labelled visits). Best value per column in bold.}
\label{tab:twobytwo}
\scriptsize\setlength{\tabcolsep}{3pt}
\begin{tabular}{llccc}
\toprule
Loss & Biomarker head & AUROC & $r$ & MAE (\ensuremath{\upmu}m) \\
\midrule
MSE + SSIM (Ebrahimi) & no & 0.941 & 0.733 & \textbf{30.5} \\
NLL + SSIM & no & \textbf{0.946} & \textbf{0.744} & 30.7 \\
MSE + SSIM & yes & 0.922 & 0.690 & 32.4 \\
NLL + SSIM (\ftbase) & yes & 0.926 & 0.697 & 33.1 \\
\bottomrule
\end{tabular}
\end{table}

\begin{table}[!t]
\centering
\caption{Input resolution and training-set size (original v1 targets; \ftbase, seed 0, 759 labelled visits). Differences to the $224$\,px, 100\% network with paired patient-bootstrap 95\% CIs.}
\label{tab:reslc}
\scriptsize\setlength{\tabcolsep}{2.5pt}
\begin{tabular}{lccccc}
\toprule
Setting & AUROC & $r$ & MAE & $\Delta$AUROC & $\Delta$MAE \\
\midrule
224\,px, 100\% & 0.908 & 0.681 & 33.5 & -- & -- \\
448\,px, 100\% & 0.897 & 0.716 & 31.3 & $-0.011$ [$-0.045$, 0.022] & $-2.2$ [$-5.9$, 1.8] \\
224\,px, 25\% & 0.870 & 0.559 & 35.2 & $-0.039$ [$-0.081$, 0.001] & $+1.7$ [$-2.2$, 5.6] \\
224\,px, 50\% & 0.919 & 0.656 & 33.8 & $+0.011$ [$-0.021$, 0.046] & $+0.3$ [$-3.5$, 4.1] \\
224\,px, 75\% & 0.886 & 0.616 & 35.9 & $-0.022$ [$-0.066$, 0.017] & $+2.4$ [$-0.3$, 5.6] \\
\bottomrule
\end{tabular}
\end{table}

\subsection{Robustness to Image Perturbations}\label{sec:robust}
The recomputed clean predictions reproduced the stored ones (largest CST difference 0.6\um). Rotations of $\pm10^\circ$ changed the AUROC by at most 0.006 and left the CST error unchanged (Table~\ref{tab:perturb}). Shifts of $\pm10$ pixels changed the AUROC within the confidence intervals ($-0.009$ and $-0.019$) but raised the CST error to 35.5 and 41.3\um, because the CST is read at the fixed centre of the cube and a shifted image moves the fovea away from it. Blur with $\sigma=1$ had no significant effect, whereas strong blur ($\sigma=2$; AUROC $-0.057$, correlation 0.619) and JPEG compression at quality 30 ($-0.038$) reduced the accuracy. The networks are therefore robust to small rotations, sensitive to misalignment of the read-out region and to loss of image detail.

\begin{table}[!t]
\centering
\caption{Perturbation of the IR input (original v1 targets; the three token-free members of \modelname, averaged; 759 labelled visits; CST read in the central 1\,mm disc as for the clean predictions). $\Delta$AUROC against the clean input with paired patient-bootstrap 95\% CIs.}
\label{tab:perturb}
\scriptsize\setlength{\tabcolsep}{3pt}
\begin{tabular}{lcccc}
\toprule
Input & AUROC & $r$ & MAE (\ensuremath{\upmu}m) & $\Delta$AUROC [95\% CI] \\
\midrule
Clean & 0.941 & 0.733 & 30.5 & -- \\
Shift $+10$\,px & 0.932 & 0.716 & 35.5 & $-0.009$ [$-0.035$, 0.014] \\
Shift $-10$\,px & 0.922 & 0.703 & 41.3 & $-0.019$ [$-0.049$, 0.007] \\
Rotation $+10^\circ$ & 0.941 & 0.749 & 30.4 & $-0.000$ [$-0.012$, 0.014] \\
Rotation $-10^\circ$ & 0.947 & 0.744 & 30.3 & $+0.006$ [$-0.006$, 0.020] \\
Blur $\sigma=1$ & 0.929 & 0.715 & 32.3 & $-0.012$ [$-0.031$, 0.003] \\
Blur $\sigma=2$ & 0.884 & 0.619 & 37.3 & $-0.057$ [$-0.097$, $-0.024$] \\
JPEG quality 30 & 0.903 & 0.647 & 33.0 & $-0.038$ [$-0.066$, $-0.017$] \\
\bottomrule
\end{tabular}
\end{table}

\subsection{OCT Biomarkers}\label{sec:bmres}
Edema-related findings were recognised from the IR image alone (Table~\ref{tab:bm}), with AUROCs of 0.89 for DRT/ME, 0.83 for IRF and 0.80 for intraretinal hemorrhages. Without tokens, the line-pooled loss reached a mean AUROC of 0.682, against 0.643 for a trained linear probe and 0.685 with OCT-aligned tokens ($+0.003$, $-0.013$ to $0.019$), so the gain comes from the loss and not from the tokens. Because the labels refer to whole B-scans, the read-out is validated only at the level of a B-scan line, not at its position along the line. Vitreous debris, PAVF and FAVF remained at chance level.

\begin{table}[!t]
\centering
\caption{OCT biomarkers from the IR image (networks trained with the original v1 targets; 185 volumes of 87 patients, out of fold, B-scan AUROC). The base U-Net with an untrained read-out, a trained linear probe or the line-pooled loss; \ftoct\ uses the line-pooled loss with OCT-aligned tokens. Patient-level 95\% CI of the mean: 0.657--0.704 (line-pooled) and 0.661--0.709 (\ftoct). DRT/ME: diffuse retinal thickening or macular edema; EZ: ellipsoid zone; PAVF/FAVF: partially/fully attached vitreous face. Best value per row in bold.}
\label{tab:bm}
\scriptsize\setlength{\tabcolsep}{3pt}
\begin{tabular}{lcccc}
\toprule
Biomarker & Untrained & Probe & Line-pooled & \ftoct \\
\midrule
DRT/ME & 0.80 & 0.84 & 0.88 & \textbf{0.89} \\
Intraretinal fluid & 0.77 & 0.80 & \textbf{0.84} & 0.83 \\
Intraretinal hemorrhages & 0.71 & 0.76 & 0.75 & \textbf{0.80} \\
EZ disruption & 0.52 & 0.58 & \textbf{0.74} & \textbf{0.74} \\
Intraretinal hyper-refl.\ foci & 0.68 & 0.69 & 0.71 & \textbf{0.72} \\
Preretinal tissue & 0.49 & 0.56 & 0.65 & \textbf{0.68} \\
Vitreous debris & 0.53 & 0.52 & \textbf{0.55} & \textbf{0.55} \\
PAVF & 0.52 & \textbf{0.54} & 0.52 & 0.49 \\
FAVF & \textbf{0.51} & 0.49 & 0.50 & 0.47 \\
\midrule
Mean & 0.614 & 0.643 & 0.682 & \textbf{0.685} \\
\bottomrule
\end{tabular}
\end{table}

\subsection{Uncertainty and Referral}\label{sec:unc}
Table~\ref{tab:intervals} compares the uncertainty scores under the same calibration. The Gaussian interval $\pm1.96\,U$ covered 92.6\% of the visits but only 75.3\% of the ci-DME visits. With global conformal scaling, every score reached an overall coverage of 93.9--95.0\%, but $U$ and the constant width covered thick retinas poorly (63.4\% and 41.5\% above 400\um). With Mondrian calibration, the constant width gave the narrowest intervals ($\pm68.2\um$) and the best interval score, whereas $U$ covered thick and edematous visits better (90.2\% and 94.4\% against 75.6\% and 84.3\%) at a slightly larger width ($\pm73.2\um$). The Ebrahimi seed spread reached the same coverage of thick and edematous visits, but with wider intervals ($\pm89.9\um$) and a worse interval score (235.8 against 202.4). All Mondrian intervals stayed below the nominal overall coverage (91.4--93.1\%), and the coverage of single folds varied widely (for $U$, 76.2 to 99.4\%), as expected for folds of about 17 patients with correlated visits. At equal coverage of thick and edematous visits, $U$ therefore gives narrower intervals than the seed spread, whereas the constant width is narrowest overall but covers thick retinas poorly. For ranking ci-DME errors, the spreads of the networks (AURC 0.042 and 0.043) were better than $U$ (0.070).

$U$ correlates with the predicted CST ($r=0.78$) and therefore acts largely as a disease score: of the 10\% least certain visits, 64.5\% were ci-DME. Referring the 20\% least certain visits raised the system sensitivity from 78.7 to 88.8\% at a total OCT burden of 24.1\%, with a specificity of 95.9\% and a CST error of 21.6\um\ on the kept visits (Table~\ref{tab:ref}). At the same burden, referral by the predicted CST reached 89.9\%, and so did referral by the distance to 300\um. The difference between $U$ and the predicted CST was $-1.1$ points ($-8.6$ to $4.8$), so no benefit of the uncertainty for referral was found in this sample, and an advantage or disadvantage of the size of the interval cannot be excluded.

\begin{table*}[!tb]
\centering
\caption{95\% CST intervals under the same calibration for every uncertainty score (original v1 targets; 759 labelled visits; scales fitted on the other four folds). Global: one scale; Mondrian: one scale per bin of the predicted CST. Interval score: Winkler, lower is better. AURC: area under the risk--coverage curve of the ci-DME error, visits ordered from most to least certain. Best value per column in bold.}
\label{tab:intervals}
\scriptsize\setlength{\tabcolsep}{4pt}
\begin{tabular}{llccccccc}
\toprule
 & & \multicolumn{3}{c}{All visits} & \multicolumn{2}{c}{Thick and edematous visits} & & \\
\cmidrule(lr){3-5}\cmidrule(lr){6-7}
Score & Calibration & \makecell{Coverage\\(\%)} & \makecell{Half-width\\(\ensuremath{\upmu}m)} & \makecell{Interval\\score} & \makecell{Coverage\\$>$400\,\ensuremath{\upmu}m (\%)} & \makecell{Coverage\\ci-DME (\%)} & \makecell{Coverage per fold\\(\%, range)} & AURC \\
\midrule
$U$ & Gaussian, $q=1.96$ & 92.6 & 70.9 & -- & 53.7 & 75.3 & -- & 0.070 \\
\midrule
Constant width & global & \textbf{95.0} & 95.6 & 294.6 & 41.5 & 71.9 & 90.6--99.3 & -- \\
\modelname\ spread & global & 93.9 & 84.2 & 229.2 & 73.2 & 85.4 & 88.1--100 & \textbf{0.042} \\
Ebrahimi seed spread & global & \textbf{95.0} & 85.6 & 239.2 & 80.5 & 89.9 & 86.9--100 & 0.043 \\
$U$ & global & 94.5 & 80.0 & 233.8 & 63.4 & 79.8 & 85.0--100 & 0.070 \\
\midrule
Constant width & Mondrian & 92.5 & \textbf{68.2} & \textbf{197.7} & 75.6 & 84.3 & 78.1--98.7 & -- \\
\modelname\ spread & Mondrian & 91.4 & 81.0 & 218.2 & 85.4 & 92.1 & 73.8--100 & \textbf{0.042} \\
Ebrahimi seed spread & Mondrian & 93.1 & 89.9 & 235.8 & \textbf{90.2} & \textbf{94.4} & 88.1--99.3 & 0.043 \\
$U$ & Mondrian & 91.8 & 73.2 & 202.4 & \textbf{90.2} & \textbf{94.4} & 76.2--99.4 & 0.070 \\
\bottomrule
\end{tabular}
\end{table*}

\begin{table}[!t]
\centering
\caption{Referral by $U$ (original v1 targets; 759 labelled visits): the least certain visits go to OCT. Total burden includes kept visits predicted positive. Random: expected system sensitivity of random referral.}
\label{tab:ref}
\scriptsize\setlength{\tabcolsep}{3pt}
\begin{tabular}{lcccc}
\toprule
Visits kept by the model & 100\% & 90\% & 80\% & 70\% \\
\midrule
Referred visits & 0 & 76 & 152 & 228 \\
ci-DME among referred & -- & \makecell{49\\(64.5\%)} & \makecell{72\\(47.4\%)} & \makecell{77\\(33.8\%)} \\
Total OCT burden (\%) & 18.6 & 19.4 & 24.1 & 32.9 \\
Kept ci-DME detected & 70 / 89 & 23 / 40 & 7 / 17 & 4 / 12 \\
System sens.\ (\%) & 78.7 & 80.9 & 88.8 & 91.0 \\
\quad random referral & -- & 80.8 & 82.9 & 85.1 \\
Spec.\ among kept (\%) & 89.4 & 92.5 & 95.9 & 96.5 \\
CST MAE kept (\ensuremath{\upmu}m) & 29.8 & 24.0 & 21.6 & 21.9 \\
\bottomrule
\end{tabular}
\end{table}

\subsection{Target Validation and Refined Targets}\label{sec:seg}
\begin{figure*}[!tb]
\centering
\includegraphics[width=\textwidth,trim=0 135 0 0,clip]{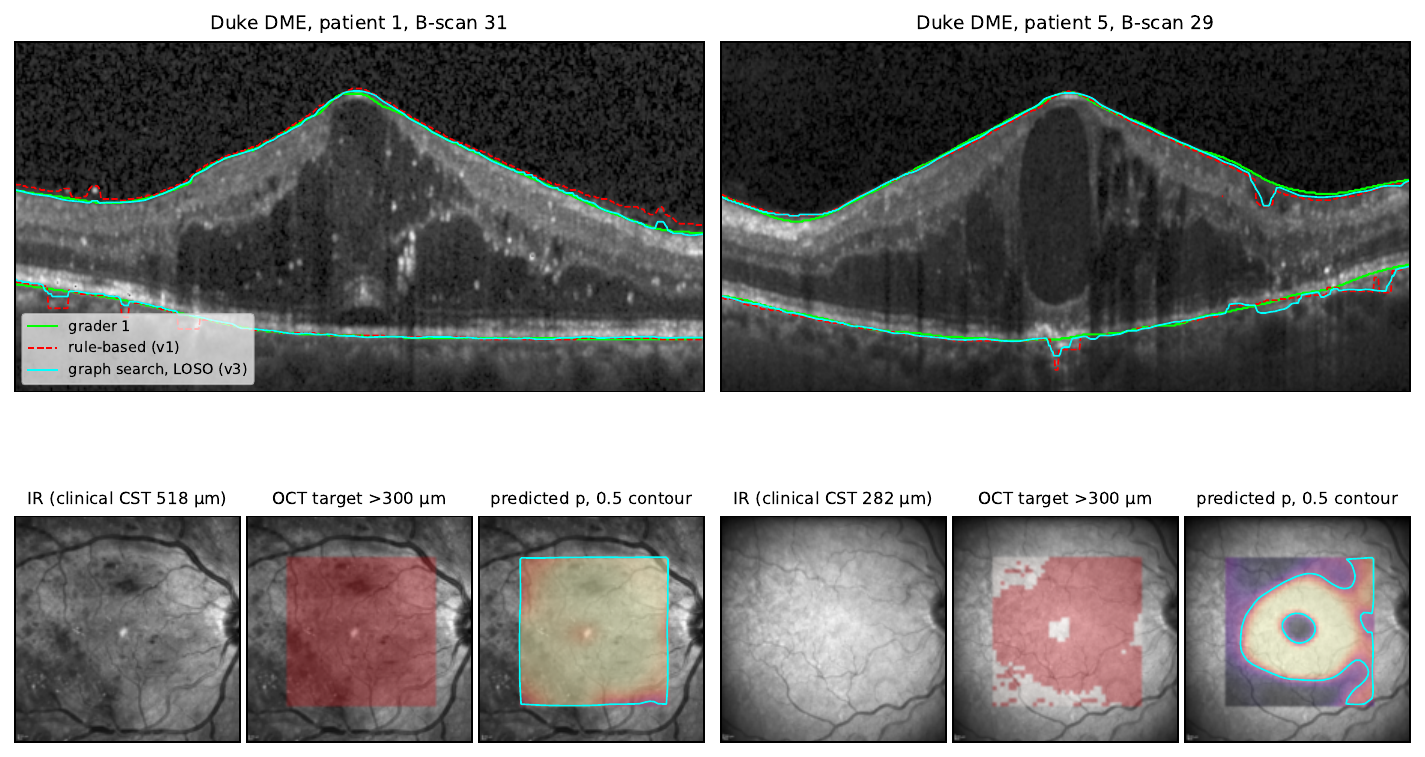}
\caption{Duke DME B-scans with grader 1 (green), the rule-based extractor (v1, red, dashed) and the leave-one-subject-out graph search (v3, cyan).}
\label{fig:seg}
\end{figure*}

On Duke DME, the leave-one-subject-out graph search (v3) reduced the boundary errors from 8.7 and 9.0\um\ to 4.8 and 5.0\um, at the level of the second grader (4.9 and 4.9\um) and comparable to the published kernel-regression method of Chiu~\cite{chiu2015kernel} (5.7 and 5.1\um), whose outputs were scored with the same code (Table~\ref{tab:duke}, Fig.~\ref{fig:seg}). The total-thickness error of v3 (7.3\um) remained above that of the second grader (6.8\um) and of Chiu (5.6\um). On OLIVES, the refined targets agreed better with the clinical CST ($r$ 0.841 and 0.835, errors 16.4 and 16.6\um\ for v2 and v3, against 0.824 and 23.8\um\ for v1).

All methods were then retrained on v3 (Supplementary Tables S3--S5 give v1). Against v1, \modelname\ changed by $-0.005$ in AUROC ($-0.018$ to 0.005), $+0.010$ in correlation ($-0.002$ to 0.023) and $-0.4\um$ in error ($-1.8$ to 0.9); the Ebrahimi seed average changed by $-0.003$, $+0.012$ and $-1.2\um$, all within the confidence intervals. Map errors fell by 3 to 4\um\ for the U-Nets and the mean training map and by 1.6\um\ for DeepRT, mainly because the v3 targets are less noisy. Reducing the target error against the clinical CST by about 30\% thus changed the CST accuracy of the models by less than their confidence intervals, and the ranking of the published methods against \modelname\ in pooled AUROC and correlation did not change; among the variants of \modelname, the version without biomarker labels moved from just below \modelname\ in pooled AUROC on v1 (0.942 against 0.943) to above it on v3 (0.946 against 0.938).

\begin{table}[!t]
\centering
\caption{Boundary segmentation on Duke DME (110 B-scans, 10 patients). Mean absolute errors in \ensuremath{\upmu}m against grader 1. LOSO: settings chosen leave-one-subject-out. The main comparison (Tables~\ref{tab:main}--\ref{tab:ext1}) uses v3. Best value of the automatic methods per column in bold.}
\label{tab:duke}
\scriptsize\setlength{\tabcolsep}{4pt}
\begin{tabular}{lccc}
\toprule
Method & ILM & BM & Thickness \\
\midrule
Rule-based (v1 targets) & 8.7 & 9.0 & 15.8 \\
Graph search, band 10 (v2) & 5.3 & 5.3 & 7.8 \\
Graph search, LOSO (v3) & \textbf{4.8} & \textbf{5.0} & 7.3 \\
Chiu 2015~\cite{chiu2015kernel} & 5.7 & 5.1 & \textbf{5.6} \\
\midrule
Grader 2 & 4.9 & 4.9 & 6.8 \\
\bottomrule
\end{tabular}
\end{table}

\subsection{Thickened Region}\label{sec:region}
\begin{figure*}[!tb]
\centering
\includegraphics[width=0.85\textwidth]{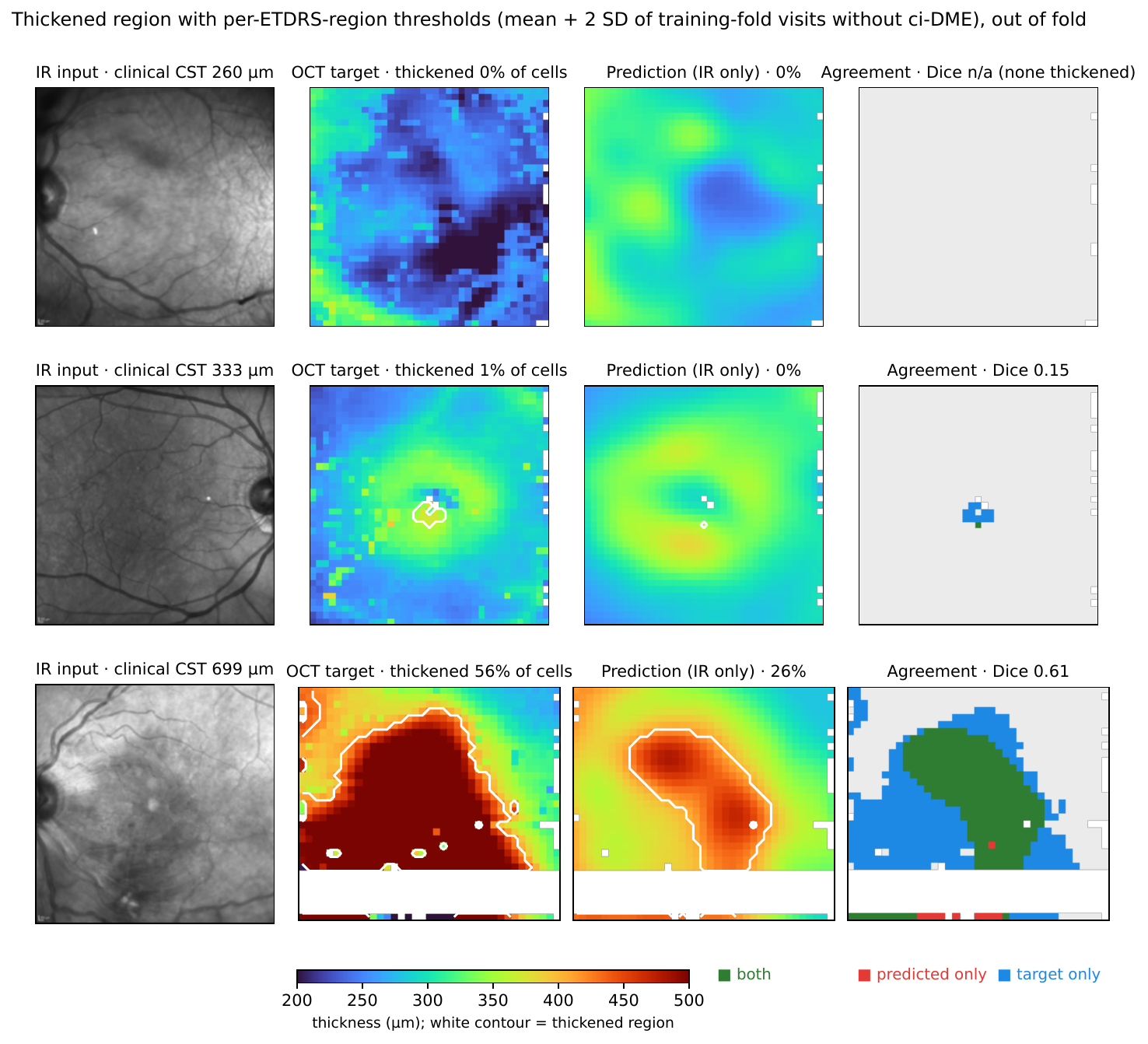}
\caption{Thickened region with per-ETDRS-region thresholds, out of fold. Rows: one visit per clinical-CST band (below 300, 300--400 and above 400\um), drawn at random with a fixed seed. Columns: IR input, OCT target and prediction (white contour: thickened region), and agreement (green: both; red: predicted only; blue: target only). Prediction: \modelname, single network (original v1 targets).}
\label{fig:region}
\end{figure*}

With a single 300\um\ limit, 63\% of all valid cells are marked as thickened, because the normal parafoveal retina often exceeds 300\um; calling every cell thickened would already give a pooled Dice of 0.78, close to the 0.80 of the model. With thresholds per ETDRS region (centre 329--343\um, inner ring 391--405\um, outer ring 387--413\um\ and the remaining map 395--424\um, depending on the fold), 9.2\% of the cells are thickened. The predicted map then segmented the thickened region with a pooled AUPRC of 0.48 and a pooled Dice of 0.45, against 0.17 for calling every cell thickened, but the Dice per visit was only 0.16. The IR image therefore localises the thickened region only coarsely (Fig.~\ref{fig:region}).

\subsection{Cohort Effects}\label{sec:cohort}
Beyond the within-trial results, the model followed changes within patients: around each patient's mean, the deviations of the predicted CST and those of the clinical CST correlated at $r=0.709$ (755 visits, 83 patients), and 78.6\% of the 103 changes of at least 25\um\ had the correct sign. Applied to colour photographs made IR-like, the networks carried little thickness information (Supplementary Section S1); the DME AUROC was 0.66 on IDRiD and Messidor-2 and 0.595 (0.497 to 0.685) on OEFI, the only public set with colour photographs and OCT of the same eyes.

\section{Discussion}\label{sec:disc}
The main finding is negative for architecture design. On the same patients and folds, dense OCT supervision and model averaging carried the accuracy among the tested U-Net variants, and a seed average of the Ebrahimi network was as accurate as the multi-encoder average, both within trials and pooled. Foundation-model tokens did not add accuracy, even when aligned with OCT, the biomarker head reduced accuracy, and training without any biomarker labels gave the same result. These findings are only visible in a controlled comparison, which is why the study is presented as a benchmark. Its contributions are the corrected and audited index with targets of documented accuracy, the same-protocol comparison reported within trials and per eye, the controlled analyses of the design factors, the biomarker read-outs and a fair comparison of uncertainty scores.

The size of the effect should be read against the simple baselines. Within Prime, where most eyes are thin, no model was more accurate than predicting the median CST, and pooled over both trials the average of fifteen networks improved the CST error of the constant prediction by only 4.3\um. The models are useful for ranking visits (trial-stratified AUROC about 0.89) and for thick retinas, where they reduce the error of the constant prediction by more than half, but the limits of agreement of $\pm88\um$ preclude measurement in a single eye.

The uncertainty results are similarly modest. When every score receives the same thickness-binned calibration, the proposed uncertainty covers thick and edematous visits better than a constant width and as well as a seed spread with narrower intervals, but it ranks errors worse than the spreads, and its overall empirical coverage stays below the nominal level. For referral it performed no better than ranking visits by predicted thickness (difference $-1.1$ points, 95\% CI $-8.6$ to 4.8). Claims that uncertainty improves fundus-based referral should therefore be tested against such baselines and with confidence intervals.

The external test is the strongest qualification of these results. On FairVision, which differs in site, fundus device, field of view and OCT protocol, the thickness of the individual eye was not recovered, although the coarse map shape was. The thickness information learned on OLIVES is therefore specific to the acquisition; models would have to be trained or adapted on paired data from each target device, and claims of fundus-based thickness prediction should be supported by such an external test.

A clinical role of these results is limited at present. All IR images in OLIVES were acquired together with an OCT scan, so the OCT result was available for every imaged eye. A benefit would require IR images from settings without OCT, such as standalone scanning-laser ophthalmoscopes, whose images differ in device, field and registration. The networks were robust to small rotations but lost accuracy under strong blur and compression, and a shifted image raised the CST error because the read-out region is fixed, which would matter for images of lower quality or other fields of view. The transfer to colour photographs, which are the common screening modality, was weak on three external sets and is therefore reported only in Supplementary Section S1; a colour model would require training on paired colour photographs and OCT. Earlier colour-photograph work on trial data reported higher discrimination~\cite{arcadu2019}, but it used far larger training sets, other thresholds and time-domain OCT references, so the numbers cannot be compared directly.

The study has several limitations. Training data come from one device, two trials and 87 patients, and the only external cohort available used another site and protocol, on which the thickness did not transfer; its reference thickness has no micrometre scale, so only correlation and ranking could be tested. The pooled results are inflated by the difference in prevalence between the trials, which is why within-trial results form the main comparison. The main tables use the refined targets, but the secondary analyses were run on the original targets, whose boundary error is about twice that of a second grader; the main results changed by less than their confidence intervals between the two. The boundaries were validated on 110 Duke B-scans of another scan protocol of the same device rather than on OLIVES, and the targets contain no fluid segmentation. Biomarker labels exist for only 185 volumes and validate only the B-scan line. The ci-DME label uses a single 300\um\ cut-off because sex is not recorded. DeepRT was not tuned beyond its public settings. The resolution and training-size analyses used one seed and cannot separate the contributions of image information, resolution and sample size. The perturbation test excluded the token networks. Finally, the conformal intervals are cross-conformal and their coverage is empirical, without a formal guarantee.

\section{Conclusion}\label{sec:conc}
On public data and the same patient folds, a Spectralis IR image predicted the macular thickness and centre-involving DME with a within-trial AUROC of about 0.89 and recognised edema-related OCT biomarkers at the level of a B-scan line. The thickness networks were trained on targets extracted from the paired OCT, with grader biomarker labels for twelve of the fifteen networks and clinical CST for the calibration of the read-out; removing the biomarker labels did not reduce accuracy. The gain over a constant prediction lies in ranking visits and in thick retinas, and among the tested U-Net variants model averaging rather than the architectural additions determined the accuracy. The proposed uncertainty matched the coverage of a seed spread for thick and edematous visits with narrower intervals, but offered no benefit over the predicted thickness for referral. On an external cohort from another site and protocol, however, the thickness did not transfer. Future work should adapt and test the models on paired data from other devices and on IR images acquired without OCT, train colour models on paired colour photographs and OCT, and develop patient-level conformal calibration with a formal coverage guarantee. The corrected index, the folds, the code, the trained models and the dated protocol are released as a benchmark.

\section*{Ethics statement}
This study used only publicly available, de-identified datasets (OLIVES, Duke DME, IDRiD, Messidor-2, OEFI and Harvard FairVision DR), which were collected and released by their original investigators with the approvals stated in their publications. No new data were collected, and no further ethical approval was required.

\section*{Funding}
This research did not receive any specific grant from funding agencies in the public, commercial or not-for-profit sectors.

\section*{Declaration of competing interest}
The authors declare that they have no known competing financial interests or personal relationships that could have appeared to influence the work reported in this paper.

\section*{Declaration of generative AI and AI-assisted technologies in the writing process}
During the preparation of this work the authors used an AI assistant for language editing and for help with analysis code. After using this tool, the authors reviewed and edited the content as needed and take full responsibility for the content of the publication.

\section*{Data and code availability}
All datasets are publicly available from their original sources~\cite{prabhushankar2022olives,chiu2015kernel,porwal2018idrid,decenciere2014messidor,krause2018grader,hughescano2024oefi,luo2026fairvision}. The code, the corrected OLIVES index with the list of exact duplicates, the patient folds, the target-extraction code and an extract of the dated protocol log for this study (docs/protocol.md, with the planned analyses, amendments and results; posted publicly on 25 December 2026) are available at \url{https://github.com/Sohaibsul/fundusthick}. The trained networks on the original (v1) and refined (v3) targets, including the version without biomarker labels, are available at \url{https://huggingface.co/sohaibsulman/fundusthick}.

\section*{Acknowledgements}
This paper reports the first stage of the MS thesis ``CUA-Net: A Clinically Guided Uncertainty-Aware Network for Multimodal DR Segmentation'' (FAST-NUCES, Islamabad), which concerns OCT-supervised thickness and edema estimation from IR fundus images; later stages address lesion segmentation and grading.

\section*{Appendix A. Supplementary material}
Supplementary material associated with this article contains: Section S1, the exploratory transfer of the networks to colour fundus photographs (IDRiD, Messidor-2 and OEFI; methods and results); Section S2 with Table S1, the TRIPOD+AI checklist with the location of each item in the manuscript; Section S3 with Table S2, the within-trial results of Table~\ref{tab:main} with patient-bootstrap 95\% confidence intervals; and Section S4 with Tables S3--S5, the main comparison, the pooled results and the map quality (Tables~\ref{tab:main}--\ref{tab:ext1}) on the original v1 targets.

\FloatBarrier
\bibliographystyle{elsarticle-num}
\bibliography{references}

\FloatBarrier
\end{document}